\documentclass[sn-mathphys-num]{sn-jnl}

\usepackage{graphicx}%
\usepackage{multirow}%
\usepackage{amsmath,amssymb,amsfonts}%
\usepackage{amsthm}%
\usepackage{mathrsfs}%
\usepackage[title]{appendix}%
\usepackage{xcolor}%
\usepackage{textcomp}%
\usepackage{manyfoot}%
\usepackage{booktabs}%
\usepackage{algorithm}%
\usepackage{algorithmicx}%
\usepackage{algpseudocode}%
\usepackage{listings}%
\usepackage[inline]{enumitem}
\usepackage{array}
\usepackage{subfig}
\usepackage{natbib}

\usepackage{lineno}
\usepackage{changes}

\newcommand\wordcount{
    \immediate\write18{texcount -sub=section \jobname.tex  | grep "Section" | sed -e 's/+.*//' | sed -n \thesection p > 'count.txt'}
(\input{count.txt}words)}

\usepackage{todonotes}

\theoremstyle{thmstyleone}%
\theoremstyle{thmstyletwo}%

\theoremstyle{thmstylethree}%

\usepackage{xcolor}

\begin{document}


\title{
Rethinking Abstraction in AI
}

\author*[1]{\fnm{Filip} \sur{Ilievski}}\email{f.ilievski@vu.nl}

\author*[2]{\fnm{Zeynep G.} \sur{Saribatur}}\email{zeynep.saribatur@tuwien.ac.at}

\author[3]{\fnm{Claus-Christian} \sur{Carbon}}

\author[4]{\fnm{Robert L.} \sur{Goldstone}}

\author[5]{\fnm{Pascal} \sur{Hitzler}}

\affil[1]{Vrije Universiteit Amsterdam, Amsterdam, The Netherlands}

\affil[2]{TU Wien, Vienna, Austria}

\affil[3]{University of Bamberg, Bamberg, Germany}

\affil[4]{Indiana University, Bloomington, IN, USA}

\affil[5]{Kansas State University, Manhattan, KS, USA}

\clearpage
\newpage
\abstract{
As AI systems, especially foundation models, become societally impactful agents, understanding their abilities and shortcomings becomes increasingly important. Today's statistical AI often learns patterns that fail to generalize to novel contexts, prompting renewed interest in abstraction. We argue that abstraction remains a key challenge for AI meant to empower users reliably, and that progress requires critically examining what abstraction entails. Specifically, four aspects that current AI leaves implicit should become explicit objects of modeling and evaluation: the \textit{levels} at which abstraction operates, the \textit{purpose} that selects among them, the \textit{ambiguity} that keeps alternative interpretations open, and the \textit{interaction} through which abstractions are revised. We view abstraction as a process of representational reorganization in which levels are constructed and invoked in context. Its purposes range from generalization and problem solving to explanation, communication, and creative exploration, and each goal shapes what an abstraction must preserve. Ambiguity plays a productive role, signaling where an abstraction can be further reified or contextualized. Finally, abstraction is abductive: it proposes, tests, and revises hypotheses about what matters, and interaction with others supplies the surprises and challenges that drive this revision. These observations point to a vision for AI that abstracts, requiring taxonomies of abstraction levels, new evaluation approaches, and methods that abstract productively in human-AI collaboration.
}


\maketitle



\tableofcontents
\newpage


\section{Introduction}




Abstraction \textit{pervades human thought and culture.} We associate it easily with abstract art; yet even a photorealistic painting or a photograph abstracts from its subject by selecting a viewpoint, a frame, and a moment, and music organizes raw sound into patterns of pitch, rhythm, and harmony. Mathematics is abstraction in its purest form, using formalisms and qualitative models to describe nature and society. Language, perhaps the most consequential abstraction of all, compresses experience into shared symbols and thereby enables the complex coordination on which our social world depends. The same holds for the artifacts and institutions we build: code, software architectures, models, and stories; rights, money, laws, and nations. Abstraction, in short, is everywhere.

Abstraction is \textit{fundamental to how we make sense of complex information}~\cite{holyoak2025human}. When confronted with dense and overwhelming details, we rarely represent or reason about everything at once. Instead, we selectively focus on some aspects, disregard others, and organize what remains into structures useful for the situation at hand. This ability is demonstrated in diverse forms of human cognition, from conceptual metaphors and artistic reduction to scientific models and everyday reasoning.
For example, a topological transit map abstracts away metric distances to communicate network connectivity, while low-dimensional latent spaces expose underlying structural analogies. 

Abstraction can be defined as the \textit{act of ``distill[ing] the essence from its superficial trappings''~\cite{saitta2013abstraction}}.\footnote{We distinguish abstraction from generalization. \emph{Generalization} is typically defined as ``the process of transferring knowledge or skills from specific instances or exemplars to new contexts''~\citep{son2008simplicity}, to refer to identifying commonalities across examples, whereas \emph{abstraction} more broadly retains what is essential while omitting or reorganizing other aspects. 
We return to this distinction in Sections~\ref{sec:purpose} and~\ref{sec:vision}.} 
Two aspects of this definition stand out. First, ``distilling'' denotes both a process and its product, such as an abstract model, representation, or concept. Second, what counts as essential is not fixed. It depends on context and purpose. This raises the question: who, and what, decides what matters? For humans, the answer emerges from purpose, context, and interaction with others. In current AI, it is largely settled implicitly at design time, through training objectives and benchmarks.


Despite its ubiquity in human thought and culture, abstraction \textit{remains a challenge for AI}. This difficulty has increasingly come into focus through the ARC challenge~\cite{chollet2019measure} and abstract visual reasoning puzzles more broadly~\cite{hernandez2016computer,jiang2024marvel,weitnauer2023perception}, as well as through renewed interest in analogy-making~\cite{holyoak2025human,sourati2024arn} and lateral thinking~\cite{kraaijveld2025columbus}. Progress on these fronts matters beyond benchmark performance. 
Abstraction is central to how humans reason, communicate, and generalize, and AI systems that share this capacity are better positioned to become genuine human-centric collaborators: systems that reliably augment human capabilities in ways people can trust.

Abstraction is gradually gaining traction in statistical AI, and for good reason: there is evidence that \textit{many problems in AI become much easier once the right abstract representation is in place}~\cite{khayatkhoei2025mllms,kraaijveld2025columbus}. How to construct such representations dynamically, minimally, and on the fly, however, remains an open problem~\cite{tenenbaum2026language}. The representations that emerge in statistical models appear poorly aligned with this goal, while the structures of symbolic AI have traditionally lacked the flexibility to account for contextual and pragmatic factors.

\begin{figure}
    \centering
    \includegraphics[width=\linewidth]{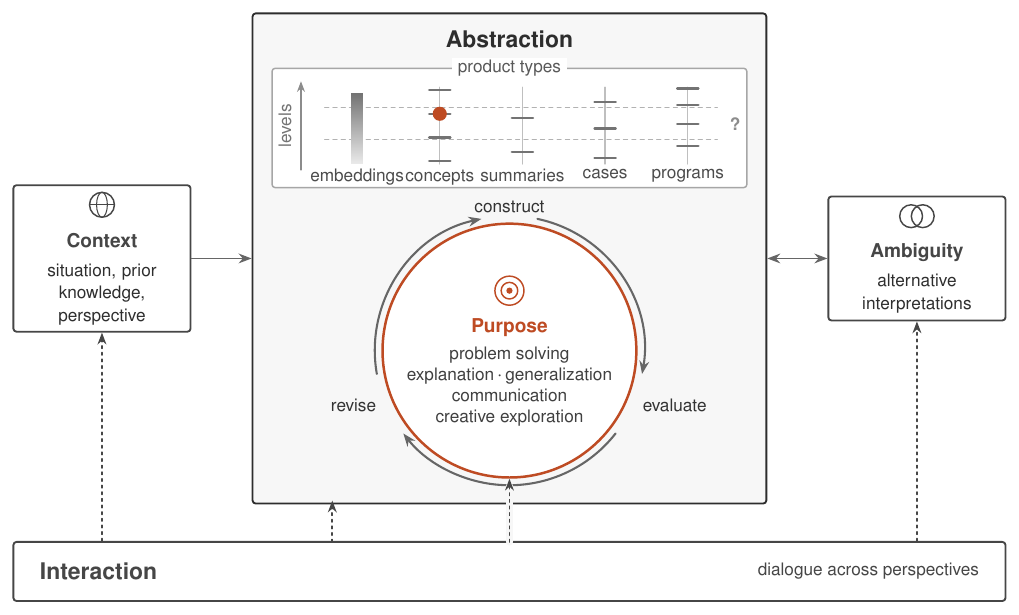}
    \caption{Abstraction as an iterative, abductive \textbf{process}. Guided by its \textbf{purpose}, an agent constructs an \textbf{abstraction} (at a suitable level that best accounts for the context, drawing on different abstraction types (horizontal axis) and levels (vertical axis)), evaluates whether it serves that purpose, and revises it (retain, refine, or replace). \textbf{Context} shapes what is relevant; \textbf{ambiguity} in the situation can be resolved or deliberately kept open. \textbf{Interaction} between humans and/or AI agents can change the interpretation of the situation, the abstraction, and the purpose itself.}
    \label{fig:framework}
\end{figure}

In this Perspective, which reflects one viewpoint that grew out of 
an interdisciplinary seminar bringing together artists, cognitive scientists, psychologists, and AI researchers,\footnote{Dagstuhl Seminar 26092, \textit{Conveying the Essence via Abstraction: From Art to AI}, Schloss Dagstuhl, Germany, February 2026. See \url{https://www.dagstuhl.de/26092}.} we argue that \textit{the growing interest in abstraction in AI should be accompanied by a critical examination of what abstraction entails}. We make four aspects of abstraction central to our account and organize them in a conceptual framework (Fig.~\ref{fig:framework}). First, abstraction is a \textit{process} of representational reorganization in which levels are constructed and invoked in context (§\ref{sec:process}).\footnote{Our focus is thus orthogonal to work on the perceived abstractness of concepts~\cite{bolognesi2020abstraction,borghi2025role}, although the two are related: abstract concepts tend to apply to more varied exemplars, are less tied to specific contexts, and are less imageable.} Second, its \textit{purpose}, whether generalization, problem solving, explanation, communication, or creative exploration, shapes what an abstraction preserves and the form it takes (§\ref{sec:purpose}). Third, \textit{ambiguity} is a productive signal that the abstraction result can be reified or contextualized further (§\ref{sec:ambiguity}). Finally, \textit{interaction} with others supplies the surprises and challenges through which abstractions are revised; together with the preceding aspects, this makes abstraction an abductive process (§\ref{sec:interaction}). We conclude with a \textit{vision} for AI that abstracts, covering representation, reasoning about purpose and ambiguity, methods, and evaluation (§\ref{sec:vision}).

\section{Abstraction as a process}
\label{sec:process}



\paragraph{Facets of the abstraction process}

As noted before, abstraction names both a product and a process; here, we focus on the latter. An abstraction is necessarily \textit{relational}: it involves a source that is abstracted from, a resulting representation, and an agent that constructs or interprets that representation in a particular context. Changing any of the three changes the abstraction. For AI, this raises the question of whose context and purpose determine what is retained (the model's, the user's, or the designer's), to which we return in §\ref{sec:interaction}.



The process may select, suppress, group, transform, or emphasize aspects of the available information. The resulting representation is therefore more than a reduced version of the original:
it foregrounds some aspects and relegates others to the background, making particular structures and relations accessible and potentially yielding novel insights~\cite{finke1992creative,https://doi.org/10.1111/tops.12278}. We therefore understand abstraction as \textit{representational reorganization}. Generalization, which retains what is common across instances, is one such reorganization. It allows information to be regrouped, restructured, or reframed without appealing to multiple instances.

Reorganization yields \textit{levels} of abstraction. More concrete levels retain fine-grained distinctions; more abstract levels suppress or regroup details to expose broader structures. 
These levels need not form a single fixed hierarchy, because abstraction can proceed along different \textit{dimensions}. In language, for example, a concept can become less concrete (less tied to perceptual experience) or more general (covering more 
category members), and the two vary independently~\cite{bolognesi2020abstraction}. 
We use \textit{level} for a position along one such dimension, and \textit{type} for the representational format in which an abstraction is expressed, such as embeddings, concepts, summaries, cases, or programs as examples (Fig.~\ref{fig:framework}). 
Crucially, levels are not only selected but \textit{constructed}. A transit network can be represented through individual stations and routes, through neighborhoods and their connections, or through the topology of the whole network. A map for wheelchair users, however, needs a level that none of these provides -- one that groups stations by step-free access and collapses distinctions that do not matter for an accessible journey. That level did not exist before the purpose that called for it.


An important form of reorganization extracts relations that remain \textit{invariant} across the entities that instantiate them. The relation \texttt{larger-than} holds between an elephant and a mouse just as between two numbers. Gentner's structure-mapping theory treats this preservation of relational structure as central to analogy and abstraction~\cite{gentner1983structure,gentner1997structure}, and it supports transfer to situations that differ superficially from the original. Relational structure is often harder to discover than shared object properties, but comparison~\cite{loewenstein1999analogical,gentner2003we} and relational language~\cite{LOEWENSTEIN2005315,gentner2011structure} can make it salient. Abstraction thus involves not only suppressing detail but also \textit{discovering structure that is not explicit} in any single instance.

\paragraph{Abstraction process modeling in AI} 
AI systems routinely exploit multiple levels of abstraction. Hierarchical representations capture increasingly abstract visual structure~\cite{peterson2018learning}, planning approaches reason over levels of task or state abstraction~\cite{sacerdoti1974planning,DBLP:conf/ijcai/BercherAH19}, and hierarchical reinforcement learning uses temporal and state abstractions to structure learning and decision-making~\cite{barto2003recent}. These approaches demonstrate the computational benefits of reasoning at different granularities. In each, however, the levels are fixed before the task, either specified by designers or learned once and then reused, regardless of the context or purpose.

Formal methods come closer to treating abstraction as a process. In counterexample-guided abstraction refinement~\cite{clarke2003counterexample}, a coarse over-approximation of the original problem is constructed and then refined whenever it yields spurious solutions, until it is precise enough to establish the desired property. The technique has also been applied to planning and reasoning~\cite{seipp2018counterexample,saribatur2021abstraction}. Yet, the refinement criterion is fixed by the property to be verified, and refinement adds detail to a given representation rather than reorganizing it.

Foundation models offer a novel paradigm for abstraction. They can produce abstractions on the fly, for example, when prompted to state the principle behind a problem before solving it~\cite{zheng2024take}, or when trained to propose reusable abstractions for reasoning problems~\cite{qu2026rlad}. These abstractions are flexible, but it is unclear at which level they operate, how they relate to one another, and whether they remain consistent across interactions. Discovering relational structure remains particularly difficult, as benchmarks for abstract and analogical reasoning show~\cite{chollet2019measure,sourati2023robust}.


\paragraph{Reflection}

Abstraction is thus dynamic and potentially iterative. An abstraction may be constructed, evaluated, revised, or replaced as the agent's understanding or the surrounding context changes. The context includes not only the task and environment, but also the agent's prior experience, expectations, and perceptual organization, so that the same input can support different abstractions~\cite{carbon2014understanding}. Current \textit{AI captures parts of this process}: multiple levels in hierarchical approaches, iterative refinement in formal methods, and on-the-fly generation in foundation models. None, however, constructs the levels themselves in response to context. We see this as a central challenge. AI systems should not only select among given levels but build the level required by a situation. An important determinant of that level is the purpose, which we consider next.

\section{Purpose is central}
\label{sec:purpose}

\begin{table}[t]
\caption{Abstraction serves different purposes, each preserving and suppressing different aspects of its source and succeeding by a different criterion.}
\label{tab:purposes}
\small
\setlength{\tabcolsep}{4pt}
\begin{tabular}{@{}>{\raggedright\arraybackslash}p{0.17\linewidth}
                 >{\raggedright\arraybackslash}p{0.17\linewidth}
                 >{\raggedright\arraybackslash}p{0.17\linewidth}
                 >{\raggedright\arraybackslash}p{0.17\linewidth}
                 >{\raggedright\arraybackslash}p{0.21\linewidth}@{}}
\toprule
\textbf{Purpose} & \textbf{Preserves} & \textbf{Suppresses} & \textbf{Succeeds when} & \textbf{AI counterparts} \\
\midrule
Generalization \cite{son2008simplicity}
  & Structure shared across instances
  & Instance-specific detail
  & It transfers to new instances
  & Representation and concept learning~\cite{bengio2013representation,lake2015human} \\
\addlinespace
Problem solving \cite{newell1972human}
  & Decision-critical properties
  & Irrelevant search and representation complexity
  & The problem becomes tractable
  & Abstraction in planning, reasoning, reinforcement learning, and verification~\cite{backstrom2022framework,sutton1999between,clarke1994model,clarke2003counterexample} \\
\addlinespace
Explanation \cite{lombrozo2006structure,keil2006explanation}
  & Causal and structural relations
  & Details that do not account for the outcome
  & It supports understanding
  & Model summaries in explainable AI~\cite{confalonieri2021using,DBLP:journals/corr/abs-2602-03467} \\
\addlinespace
Communication \cite{grice1975logic,sperber1986relevance}
  & What matters to the recipient
  & What the recipient does not need
  & The recipient understands and can act
  & Little work treats it as an abstraction problem \\
\addlinespace
Creative exploration \cite{finke1992creative,zeki1999inner}
  & Relations not previously noticed
  & The established organization
  & It exposes new possibilities
  & Scientific discovery systems~\cite{schmidt2009distilling} \\
\botrule
\end{tabular}
\end{table}

\paragraph{Facets of abstraction purposes}

\textit{No abstraction is universally optimal}. What counts as `good' depends on what it is meant to accomplish. \textit{Purpose} determines which aspects of a context are essential and which level and type of abstraction to deploy. Purpose is therefore not only a criterion for evaluating an abstraction after it has been constructed; it also shapes the abstraction itself.


We provide an overview of the different purposes abstraction serves, which lead to different ways of abstraction, in Table~\ref{tab:purposes}.
As a more concrete example, 
consider a patient's medical record. For \textit{generalization}, as in an epidemiological study, the record is abstracted into a risk profile that suppresses individual detail while preserving structure shared across patients~\cite{son2008simplicity}. For \textit{problem solving}, as in diagnosis, the abstraction retains decision-critical symptoms and test results and discards the rest, reducing the hypothesis space~\cite{newell1972human}. For \textit{explanation}, it foregrounds the causal relations that account for the patient's condition~\cite{lombrozo2006structure,keil2006explanation}. For \textit{communication}, it selects and organizes information according to what matters to the recipient~\cite{grice1975logic,sperber1986relevance} -- a coded summary for a specialist or a plain-language narrative for the patient. For \textit{creative exploration}, records may be reorganized to expose relationships no one was looking for, such as an unexpected cluster of symptoms~\cite{finke1992creative,zeki1999inner}. Thus, the same input may be abstracted differently for different purposes. 

\begin{figure}[t]
  \centering
  \begin{minipage}[c]{0.63\linewidth}
    \subfloat[]{\includegraphics[width=\linewidth]{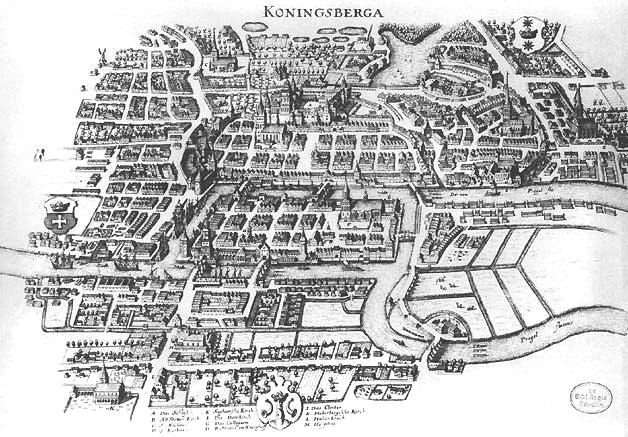}}
  \end{minipage}\hfill
  \begin{minipage}[c]{0.34\linewidth}
    \centering
    \subfloat[]{\includegraphics[width=\linewidth]{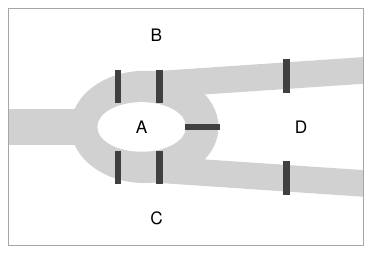}}\\[-2pt]
    \subfloat[]{\includegraphics[width=0.7\linewidth]{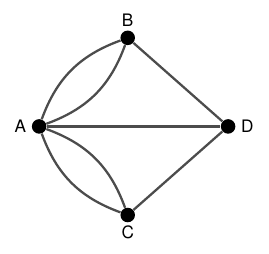}}
  \end{minipage}
  \caption{Euler's abstraction of the Seven Bridges of K\"onigsberg.
  (a) The city (map by Merian-Erben, 1652; public domain, via Wikimedia Commons).
  (b) Land masses and bridges, with geometry and buildings removed.
  (c) Euler's graph: land masses become vertices and bridges become edges. One could argue that even (c) has a lot of superficial information preserved because bridges and graph edges are both long and skinny; an adjacency matrix dispenses with that kind of superficial similarity.}
  \label{fig:konigsberg}
\end{figure}

Purpose can thus determine not only which information is preserved but also the \textit{representational format} into which a problem is translated. Euler's treatment of the Seven Bridges of K\"onigsberg (Fig.~\ref{fig:konigsberg}) is a classic example. Rather than preserving the city's geometry or distances, he represented land masses as vertices and bridges as edges, turning a geographical problem into one about network connectivity. 
The power of this abstraction was \textit{perspectival}:
features irrelevant to whether every bridge could be crossed exactly once disappeared, while the relations needed to answer that question became explicit. 
More generally, flexible intelligence may depend on the ability not merely to reason over a given representation, but to discover a representation in which a problem becomes tractable.
Research on insight problem solving and lateral thinking supports this distinction. People can become trapped by an initially natural representation, and solutions can require restructuring it by relaxing implicit constraints or decomposing familiar chunks~\cite{knoblich1999constraint,wiley2024restructuring}.


\paragraph{Purpose-aware abstraction in AI}

AI research \textit{offers counterparts for most of these purposes} (Table~\ref{tab:purposes}). For generalization, representation and concept learning exploit abstraction to transfer beyond training data~\cite{bengio2013representation,lake2015human}. For problem solving, abstraction in planning and reinforcement learning reduces computational complexity by reasoning over coarser representations~\cite{backstrom2022framework,sutton1999between}, and verification relies on constructing smaller models that preserve the relevant properties~\cite{clarke1994model,clarke2003counterexample}. For explanation, abstractions summarize complex models and highlight structures relevant to human understanding~\cite{confalonieri2021using}, with different types of abstraction affecting understanding and cognitive effort differently~\cite{DBLP:journals/corr/abs-2602-03467}. For creative exploration, scientific discovery systems identify compact laws underlying observed data~\cite{schmidt2009distilling}. Communication stands out; tailoring an abstraction to its recipient has received comparatively little attention as an abstraction problem in AI, a gap we return to in §\ref{sec:interaction}.

Recent work has begun to move beyond searching within a fixed representation, learning or generating abstractions that provide new state, action, or reasoning representations~\cite{liu2024learning,qu2026rlad}. For example, when understanding story structures, it is essential to understand how information is framed to support a coherent narrative~\cite{sullivan2023three,khojasteh2026enhancing}. Lateral thinking puzzles are designed to stimulate representational reorganization sensitive to context~\cite{kraaijveld2025columbus}. This points to an important goal -- AI systems that search not only over possible solutions, but over alternative ways of representing the problem to be solved.

\paragraph{Reflection}

In current AI, purpose is usually \textit{fixed implicitly at design time, through a training objective, a benchmark, or a prompt}. It is rarely represented, inferred, or revised by the system itself. This leaves open who decides what an abstraction is for: the designer, the user, or the model. In human-AI collaboration, the user's purpose is often unstated, may shift during a task, and may combine purposes that pull in different directions, as when a clinician needs a diagnosis that can also be explained to the patient. Purpose-aware AI should treat purpose as an explicit part of the abstraction process, to be inferred from context, negotiated with users, and revised as goals change. 

\section{Ambiguity as a vehicle}
\label{sec:ambiguity}

\paragraph{Facets of ambiguity}


We use \textit{ambiguity} broadly for any representation that admits more than one interpretation, whether through underspecification, vagueness, or multistability. Ambiguity is not only something abstraction receives as input; abstraction also creates it. By suppressing detail, an abstract representation underdetermines its instances. An edge in a graph could stand for a stone bridge, a wooden footbridge, or a ferry. What an abstraction leaves open is as much a part of it as what it commits to.

In everyday life, such openness is often \textit{productive}. It lets us adapt a recipe to a concrete situation, makes a rough plan useful despite its incompleteness, and allows a concept such as ``forest'' to apply from Brazil's rainforests to Canada's boreal forests~\cite{forests}. In art, ambiguity invites active meaning-making. In history and the humanities, it allows multiple interpretations of the same evidence to coexist and be weighed against each other~\cite{wineburg1991multip,Wansink2018multip}.

Not all ambiguity is productive, however. ``Salt to taste'' works for a stew but not for bread, where the ratio of salt to yeast affects how the dough rises. Likewise, defining a term precisely stabilizes its meaning across situations and reduces uncertainty in interaction~\cite{borghi2025role}. Purpose provides the criterion. Ambiguity is productive when it leaves open dimensions that the current purpose does not depend on, and that a future purpose might need. It is obstructive when it leaves open a dimension the current purpose depends on.

As with abstraction itself (§\ref{sec:process}), ambiguity is \textit{relational}, not simply a fixed property of the input. A stimulus that is ambiguous to one perceiver can appear determinate to another. Its resolution is also a process rather than a single event. In experiments with indeterminate two-tone images, detecting a hidden Gestalt pattern increased subsequent liking -- the Aesthetic Aha effect~\cite{muth2013aesthetic}, and ambiguity in artworks has been associated with interest and appreciation~\cite{muth2015appeal}. The semantic-instability account proposes that successive partial insights, or their anticipation, can sustain exploration without a final, uniquely correct interpretation~\cite{muth2016seins}, and the pleasure of gaining determinacy depends on the preceding perceptual episode~\cite{muth2016semantic}. 
\textit{What matters is thus not simply how much ambiguity remains, but how interpretation develops relative to expectations and opportunities for progress}.
Increased liking is not evidence of correctness.

\paragraph{Ambiguity treatment in AI}

AI often \textit{treats ambiguity as something to eliminate}. Entity and word sense disambiguation aim to identify the single correct interpretation of an input, and machine learning treats training and test labels as ground truth, so that variation in interpretation counts as noise. Consequently, recent work has shown that foundation models~\cite{testoni2025racquet} tend to overcommit to a dominant interpretation in ambiguous situations. In knowledge representation, formal semantics is designed to rule out ambiguity under a pretense of objectivity~\cite{novaes2026politics}, and fuzzy and probabilistic logics capture degrees of truth or likelihood rather than the coexistence of interpretations. This works well in controlled settings. In open settings, such as the Semantic Web, where an ontology or knowledge graph must serve many contexts~\cite{DBLP:journals/cacm/Hitzler21}, some ambiguity is required yet must be controlled for models to remain widely applicable~\cite{DBLP:journals/semweb/ShimizuHH23,DBLP:conf/iccs/HitzlerS18}; even here, ambiguity has received little attention as a property of useful abstractions~\cite{EKAW2026DialecticsofK,novaes2026politics}. 

Some lines of work do treat ambiguity as a signal, such as learning from annotator disagreement rather than collapsing it into a single label~\cite{plank2022problem}, answering ambiguous questions with multiple interpretations~\cite{min2020ambigqa}, and asking clarification questions~\cite{rao2018learning}. However, these approaches address ambiguity at the level of labels, answers, or queries, rather than as a property of the abstractions that a system builds.

\paragraph{Reflection}


\textit{Ambiguity and invariance stand in productive tension}. An abstraction \textit{gains power by becoming invariant to differences that are irrelevant to its purpose}. For Euler's translation of bridges into graphs, it does not matter whether a bridge is made of wood or stone, how long it is, or what lies beneath it. Yet this power comes from \textit{commitment}. Once a bridge becomes an edge, we can no longer construe it in terms of its material or spatial properties. Taken to an extreme, such commitment produces brittle representations that transfer well across anticipated variations but poorly when a new purpose requires a discarded dimension. Retaining some ambiguity preserves latent possibilities for active reinterpretation and reuse. Thompson's evolved Field Programmable Gate Array circuits, for example, exploited physical properties of silicon that standard digital descriptions abstract away~\cite{thompson1997evolved}, much as biological structures can acquire functions beyond those for which they were originally selected~\cite{gould1982exaptation,anthwal2013evolution}. Open-ended search methods make a related wager, preserving diverse stepping stones rather than committing to a predefined objective~\cite{lehman2011abandoning}.

For AI, this suggests a threefold challenge: (i) \textit{representing} what an abstraction commits to and what it leaves open; (ii) \textit{deciding}, in light of purpose, when to commit, when to keep alternatives open, and when to search for more information before doing either; and (iii) \textit{recovering} discarded dimensions when a new purpose requires them. 

\section{Abstraction and interaction}
\label{sec:interaction}


\paragraph{Facets of interactive abstraction}

If abstraction is context-dependent and potentially ambiguous, it cannot be fully determined in isolation. Here, we focus on \textit{interaction} through dialogue between agents with different perspectives. Interactions with tools and the physical world also shape abstraction, but lie outside our scope. Using concepts often requires others. In conversation, people align with their interlocutors and negotiate and co-construct meaning, for instance, by first establishing common ground on what a concept like `freedom' means~\cite{borghi2025role}. Such interaction involves \textit{social metacognitive mechanisms of inner dialogue and meaning negotiation, and presupposes that participants share common ground} on the terms of the exchange and can make the expected abstractions. 
When participants cannot form the abstractions others expect, misunderstandings arise. Negotiating meaning can politicize concepts and polarize opinions, although divergent views can boost creativity and problem solving~\cite{borghi2025role}.

Social interaction \textit{can produce abstractions that participants would be unlikely to construct alone}. In problem solving, dyads generate abstract representations substantially more often than individuals. Compared with individuals working alone, collaborators were more likely to replace simulations of individual gears with an abstract parity rule, and concrete depictions with relational representations such as graphs and matrices~\cite{schwartz1995emergence}. One explanation is that \textit{coordinating different perspectives creates pressure to construct a common representation} that captures what is invariant across them. More generally, peer discussion can yield genuine process gains. Students become more accurate after discussion, and correct answers are disproportionately retained even when differences in confidence are taken into account~\cite{tullis2020peer}. Peer argumentation can even correct robust misconceptions~\cite{asterhan2009transformation}. Interaction thus allows better explanations and representations to emerge and prevail.


These benefits depend on how the interaction is structured, and \textit{interaction should not be equated with rapid consensus}. For groups of humans, AI agents, or both, we propose protecting an initial phase of independent interpretation, followed by comparing the features and relations that support different readings, and finally making provisional commitments that remain open to challenge. 
This distinction between encounter, analysis, and dialectical revision is a design hypothesis, consistent with dynamic, context-sensitive accounts of aesthetic experience \cite{carbon2023need}, rather than a claim about fixed cognitive stages.
A useful test is whether dialogue changes the representation and improves transfer, not merely whether participants converge on the same wording.

Several accounts in linguistics, cognitive science, and philosophy describe how such coordination works. Gricean pragmatics explains meaning through cooperative expectations~\cite{grice1975logic}. Conceptual pacts describe how interlocutors converge on shared, temporarily stable ways of referring to things~\cite{brennan1996conceptual}. The question-under-discussion framework explains how listeners infer the implicit question an utterance addresses~\cite{roberts2015accommodation}. Prover-skeptic dialogues model how participants negotiate the meaning of concepts under counterexample challenges~\cite{lakatos1963proofs,hlobil2024reasons}. Common to all of these is that each participant forms hypotheses about what the other means and revises them when expectations fail, a point we return to below.

\paragraph{Interactive abstraction in AI}

A computational analog appears in multi-agent systems, where agents share proposed solutions and reasoning, and iteratively revise them. Multi-agent debate can improve factuality and reasoning relative to individual model responses~\cite{du2024improving}, particularly when agents use different problem-solving approaches~\cite{liu2025breaking}. 
These parallels suggest that interaction can function as an engine of abstraction. Differences among agents create variation in perspective, while the requirement to coordinate, explain, and resolve disagreement favors representations that capture structure shared across those perspectives.
An important open question is whether human--AI interaction can produce the same kind of representational gain, not merely combining complementary information, but jointly constructing abstractions that neither partner would readily have formed alone.

Communication, the purpose identified in §\ref{sec:purpose} as least developed in AI, is where this gap is most visible. Task-oriented dialogue systems track abstractions such as the dialogue state of a flight reservation (time, destination, number of passengers, price), but the frame is fixed in advance. Clarification questions~\cite{rao2018learning} address ambiguity in individual queries, but systems rarely adapt how they represent a concept to their interlocutor, or notice that an abstraction they rely on is not shared. Conceptual pacts~\cite{brennan1996conceptual} suggest what is missing -- a record of which abstractions have been established with whom, revised as the interaction proceeds.

AI does include methods for abduction. Abductive logic programming generates hypotheses that explain observations~\cite{kakas1992abductive}, Bayesian models of cognition infer latent structure from data~\cite{tenenbaum2011grow}, and entailment-tree reasoning decomposes hypotheses until they can be confirmed or refuted~\cite{kassner2023language,liu2025commonsense}. However, these methods generate and rank hypotheses within a given representation; they do not construct or revise the representation itself through interaction.

\paragraph{Reflection}
Taken together, the preceding sections suggest that \textit{abstraction is abductive, a form of inference to the best explanation}~\cite{peirce1934collected,lipton2017inference}. An abstraction is a hypothesis about what matters in a situation, including what an interlocutor means, that best accounts for it given the purpose at hand. It is neither an inductive generalization from data, which does not propose new representations, nor a deduction within a given representation, which does not revise it. Each aspect discussed so far contributes to this view. Abstraction is a process of constructing and revising representations (§\ref{sec:process}); what counts as best depends on purpose (§\ref{sec:purpose}); and ambiguity keeps alternative hypotheses available (§\ref{sec:ambiguity}). Interaction supplies what abduction needs from outside -- surprising facts that the current abstraction fails to account for, such as an unexpected use of a term or a counterexample, and evaluation, as others endorse, challenge, or retract hypotheses. For Peirce, it is precisely such a surprising fact that triggers abduction~\cite{peirce1934collected}; spurious counterexamples play the same role in abstraction refinement (§\ref{sec:process}). Abduction can occur in a single mind, as in Euler's graph, but interaction makes such surprises and evaluations more frequent and more diverse.

Current AI either learns representations inductively or reasons deductively within fixed ones, and its abductive methods operate within a given representation~\cite{zahavyposition}. What is needed is AI that treats abstractions as revisable hypotheses, generated, tested, and revised in dialogue with humans and other agents. The next Section outlines the ingredients towards such AI.

\section{Emerging directions}
\label{sec:vision}

\begin{table}[t]
\caption{Four aspects of abstraction: where current AI stands, what is needed, and how progress could be evaluated.}
\label{tab:aspects}
\small
\setlength{\tabcolsep}{4pt}
\begin{tabular}{@{}>{\raggedright\arraybackslash}p{0.13\linewidth}
                 >{\raggedright\arraybackslash}p{0.26\linewidth}
                 >{\raggedright\arraybackslash}p{0.26\linewidth}
                 >{\raggedright\arraybackslash}p{0.28\linewidth}@{}}
\toprule
\textbf{Aspect} & \textbf{Current AI} & \textbf{What is needed} & \textbf{Evaluation question} \\
\midrule
Levels \newline (§\ref{sec:process})
  & Fixed before the task, by design or learned once
  & Constructing the level a situation requires
  & Can the system build a level of abstraction that was not given in advance? \\
\addlinespace
Purpose \newline (§\ref{sec:purpose})
  & Fixed implicitly
  & Representing, inferring, negotiating, and revising purpose
  & Does the system abstract differently for different purposes, and does each abstraction serve its purpose? \\
\addlinespace
Ambiguity \newline (§\ref{sec:ambiguity})
  & Treated as noise to resolve; models overcommit to one interpretation
  & Flexibility within alternatives
  & Does the system commit, keep alternatives open, or ask when appropriate? \\
\addlinespace
Interaction \newline (§\ref{sec:interaction})
  & The frame of interpretation is fixed
  & Revisable hypotheses, constructed and refined in dialogue
  & Does dialogue change the representation and improve transfer beyond the individual agent capabilities? \\
\botrule
\end{tabular}
\end{table}

Table~\ref{tab:aspects} summarizes the four aspects of abstraction discussed in the previous sections. Given these considerations, an AI system capable of abstraction should construct, relate, and organize explicit abstractions, account for the contexts and purposes that shape the interpretation of ambiguous information, revise abstractions abductively through human––AI interaction, and undergo reliable evaluation.



\paragraph{Explicit, constructible levels}
Due to different traditions and applications, AI has developed a variety of abstraction \textit{types}. Embeddings in continuous space support semantic mapping; concepts and relations support categorization; summaries such as knowledge graphs support retrieval; cases such as prototypes support explanation; and programs support deductive reasoning and verification. These types were developed separately and lack an overarching view. A taxonomy of them (extending Fig.~\ref{fig:framework}'s horizontal axis) would map the representational formats available, and should remain open to types not yet identified. \textit{Levels} (vertical axis) are different matter. Within and across types, they should be constructed as needed rather than fixed in advance (§\ref{sec:process}). Even a single concept can be abstracted along different dimensions, as when \texttt{dog} becomes \texttt{mammal} taxonomically or \texttt{pet} functionally. Large-scale ontologies~\cite{niles2001towards} and commonsense knowledge models~\cite{ilievski2025} offer rich material for this. However, it remains open how to ground novel situations in them, for example, when drawing far analogies or constructing arguments, and how to construct, align, and switch between levels and types in context. Because higher-level abstractions, such as causal or relational structure, likely require explicit, discrete representations~\cite{westfall2026perceptual}, neurosymbolic methods~\cite{NSAI-book-mk-2026} emerge as a natural fit for this setting.

\paragraph{Modeling purpose and navigating ambiguity}
\textit{Purpose should become an explicit part of the abstraction process}: represented rather than buried in a training objective or prompt, inferred from context when unstated, negotiated with users, and revised as goals change (§\ref{sec:purpose}). Explicit purpose is also what allows a system to handle ambiguity well. Rather than resolving every ambiguity, a system should decide, given its purpose, whether to commit to an interpretation, keep alternatives open, or ask (§\ref{sec:ambiguity}). 
Current systems default to committing because preference fine-tuning collapses alternative interpretations into a single preferred response, leading models to overcommit to dominant interpretations~\cite{testoni2025racquet}. 
Potential solutions for explicit and controllable abstraction of ambiguity in light of context and purpose may lie in neurosymbolic AI techniques, such as concept learning models~\cite{lehmann2010concept}, scene knowledge graphs~\cite{khan2025survey}, and anticipatory neurosymbolic world models~\cite{liang2025visualpredicator}.

\paragraph{Abductive methods in human-AI interaction}
Alignment and productive collaboration between humans and AI require shared abstractions~\cite{ilievski2025aligning}. We \textit{propose treating these abstractions as provisional hypotheses within a hybrid loop that mirrors the three interaction phases} proposed in §\ref{sec:interaction}. First, neural components and human participants generate candidate abstractions independently; next, symbolic components check the candidates for consistency and make explicit the structure that supports each; finally, humans endorse, challenge, or retract them, yielding provisional commitments that remain open to revision. Existing abductive methods (§\ref{sec:interaction}) supply parts of this loop. Elenchus~\cite{allen2026elenchus} comes closest to the whole, letting humans refine their claims through prover-skeptic dialogue with a language model, mediated by logical abstractions. For communication, such systems also need a record of which abstractions have been established with whom, analogous to conceptual pacts~\cite{brennan1996conceptual}, so that they can be reused and revised.

Such interaction \textit{carries risks in both directions}. An AI that negotiates abstractions with users may impose its own frameworks and, when deployed to many users, homogenize the concepts they work with~\cite{anderson2024homogenization}. Conversely, it may converge too readily on a user's framing~\cite{sharma2024towards}, risking rapid consensus on a suboptimal perspective (§\ref{sec:interaction}). Protecting independent interpretation is therefore a safeguard for human participants, not only a design principle for AI.

\paragraph{Evaluating abstraction}
The framework proposed in this Perspective opens the door to a richer and more realistic view of abstraction in AI, informed by extensive work in cognitive science. It prompts a move from studying the abstractness of concepts in isolated contexts to evaluation in an interactive setting with rich context, lurking ambiguity, and sensitivity to the agent's purpose. Naturally, this entails shifting from benchmarking in lab settings to focusing on out-of-distribution generalization in autonomous or human-AI settings. 
Construct validity offers a principled approach. Recent work has transferred ideas from psychometrics to AI evaluation~\cite{freiesleben2026benchmarking,freiesleben2026establishing} and shown that many popular benchmarks violate validity criteria, such as test-retest reliability, fidelity, and consequential construct validity~\cite{bean2026measuring,gevers2026benchmarking}. The aspects discussed in this paper translate into concrete evaluation questions shown in  Table~\ref{tab:aspects}. 

\paragraph{Rethinking abstraction}
We have argued that the considerations and constructions of abstractions should be explicit and shared. What matters for abstraction depends on purpose, remains partly open where the purpose allows, and is negotiated in interaction with those whose purposes are at stake. AI that abstracts in this sense would not only generalize better, but would also be a better collaborator -- one whose abstractions people can inspect, question, and help shape.

\bmhead{Acknowledgements} 
We thank the other participants of Dagstuhl Seminar 26092, \emph{Conveying the Essence via Abstraction: From Art to AI} (February 2026), for the stimulating discussions and diverse perspectives that enriched the interdisciplinary exchange from which this Perspective emerged. The views presented here represent one perspective among those discussed at the seminar. We thank Bradley P. Allen, Matteo Perini, Anil Yaman, Mohammadhossein Khojasteh, Ammar Shaker, and Sascha Saralajew for their feedback and suggestions on earlier versions of this manuscript.

\bmhead{Competing interests}
The authors declare no competing interests.

\bibliographystyle{plainnat}
\bibliography{sn-bibliography}



\end{document}